\documentclass[letterpaper]{article} 
\usepackage{aaai2027}  
\usepackage[hyphens]{url}  
\usepackage{graphicx} 
\usepackage{natbib}  
\usepackage{caption} 
\usepackage{algorithm}
\usepackage{algorithmic}
\usepackage{amsfonts}
\usepackage{multirow}
\usepackage{pifont}
\newcommand{\cmark}{\ding{51}}
\newcommand{\xmark}{\ding{55}}
\usepackage{amsmath}
\usepackage{amssymb}
\usepackage{newfloat}
\usepackage{listings}
\DeclareCaptionStyle{ruled}{labelfont=normalfont,labelsep=colon,strut=off} 
\floatstyle{ruled}
\newfloat{listing}{tb}{lst}{}
\floatname{listing}{Listing}

\usepackage{booktabs}

\title{MASTR: Multi-Relational Adaptive Spatial-Temporal Graph Reasoning for \\ 3D Human Pose Estimation}
\author{
    Ruochen Li, 
    Shuang Chen, 
    Wenke E, 
    Farshad Arvin,
    Amir Atapour-Abarghouei
}
\affiliations{
    Department of Computer Science, Durham University, UK\\
    \{ruochen.li, shuang.chen, wenke.e, farshad.arvin, amir.atapour-abarghouei\}@durham.ac.uk\\

}

\begin{document}

\maketitle

\begin{abstract}
3D human pose estimation is a fundamental problem in computer vision that requires effective spatial-temporal reasoning. Most existing approaches follow a factorised paradigm that separately models spatial interactions and temporal dependencies of individual joints. However, this paradigm presents two limitations. First, it does not explicitly model \textit{cross-joint cross-time} (CJCT) correlations, where the state of one joint at an earlier frame may directly influence another joint at a later frame. Factorised approaches require multiple stacked layers to capture such correlations, increasing the risk of over-squashing and diluting important information.
Second, existing methods typically use fixed spatial-temporal weighting for all actions, limiting adaptability to action-specific joint dynamics.
To this end, we propose a \textbf{M}ulti-relational \textbf{A}daptive \textbf{S}patial-\textbf{T}emporal graph \textbf{R}easoning (\textbf{MASTR}) framework. It consists of two components. The Multi-Relational Spatial-Temporal Experts (MRSTE) module introduces three graph-based experts: a spatial expert for joint interaction modelling, a temporal expert that captures temporal dependencies for each joint, and a spatial-temporal expert enabling direct CJCT correlation with one-hop aggregation. Next, we introduce an Adaptive Spatial-Temporal Expert Routing (ASTER) module that performs token-wise routing to adaptively adjust the weights of the three graph experts according to action-specific dynamics. Experiments demonstrate that MASTR achieves strong performance with high computational efficiency.
\end{abstract}

\section{Introduction}
\label{sec:intro}
3D human pose estimation aims to recover articulated 3D joint coordinates from monocular 2D images or video sequences. It plays a crucial role in human behaviour understanding with broad applications in human-computer interaction \cite{rossol2015multisensor,shotton2011real,qiao2024category,li2025bpsgcn,qiao2025geometricGNN}, social robotics \cite{adeli2020sociallyrobot}, and virtual reality \cite{anvari20223d,hagbi2010shape}. The task is inherently challenging as it requires effectively modelling intricate spatial-temporal correlations across joints over time.

\begin{figure}[t]\centering
  \includegraphics[width=\linewidth]{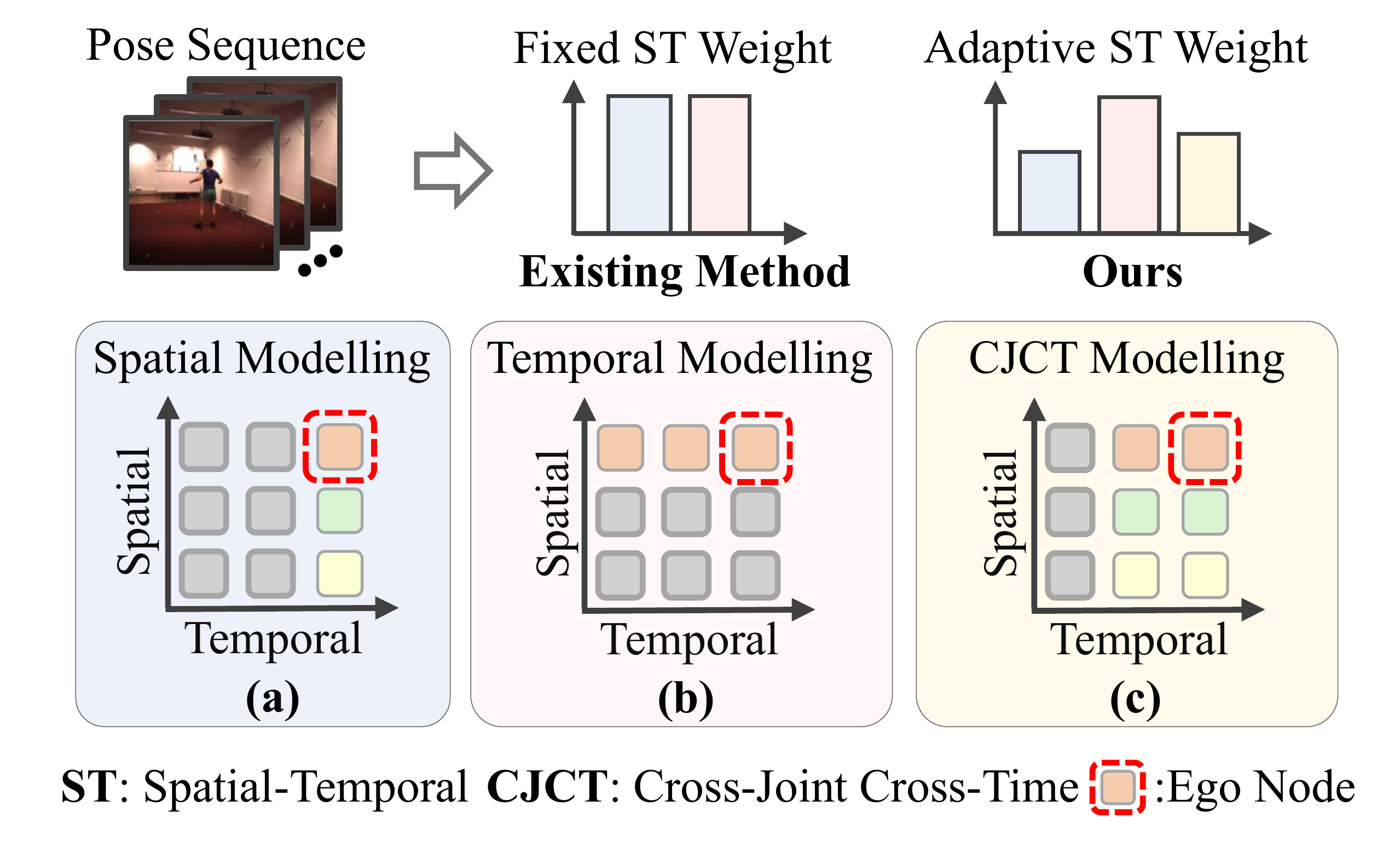}
  \caption{Conventional methods perform factorised spatial and temporal modelling (a)–(b) with fixed spatial-temporal weights. Our method introduces a novel spatial-temporal branch for directly modelling \textit{cross-joint cross-time} correlations (c) and adaptively balances spatial and temporal modelling according to action-specific dynamics.}
  \label{fig:teaser}
\end{figure}

Many works have explored spatial-temporal modelling strategies to improve the performance of 3D human pose estimation. Inspired by the success of Transformers \cite{vaswani2017attention} in natural language processing \cite{devlin2019bert} and visual recognition \cite{dosovitskiy2020imagedetr}, self-attention mechanisms have been widely adopted in pose estimation \cite{zhu2023motionbert,li2026MASC,zheng2021poseformer,zhao2023poseformerv2,zhang2022mixste,tang2023stcformer,liu2025tcpformer,peng2024ktpformer,mehraban2024motionagformer,li2026hstgformer} due to their ability to capture long-range spatial-temporal correlations among joints and frames. Pioneering works such as PoseFormer~\cite{zheng2021poseformer} and MixSTE~\cite{zhang2022mixste} employ Transformer architectures to model spatial interactions and temporal dependencies, typically via sequential spatial-temporal decomposition or layer-wise interleaving designs. To incorporate structural inductive biases, hybrid Graph Neural Network (GNN)-Transformer architectures have emerged \cite{peng2024ktpformer,mehraban2024motionagformer,zhao2022graformer,xie2025hogformer,chen2023hdformer}. Representative works such as KTPFormer~\cite{peng2024ktpformer} and MotionAGFormer~\cite{mehraban2024motionagformer} integrate graph modules to encode skeletal topology and relational constraints for better spatial-temporal modelling. Recently, Mamba-based methods \cite{huang2025posemamba} have also gained increasing attention for 3D human pose estimation, owing to their linear computational complexity and capability in modelling long-range temporal dependencies. 

Despite their success, most existing methods adopt a factorised spatial-temporal modelling paradigm, where spatial interactions are captured within each frame and temporal dependencies are modelled along individual joint trajectories. As illustrated in Figure \ref{fig:teaser} \textbf{(a)}-\textbf{(b)}, such designs restrict information propagation to separate intra-frame spatial and same-joint temporal pathways. However, human motion often involves interactions between different joints across time, which we refer to as \textit{Cross-Joint Cross-Time} (CJCT) correlations (Figure \ref{fig:teaser} \textbf{(c)}). For instance, during a kicking action, the configuration of the supporting knee in earlier frames may directly influence the state of the swinging foot at later timestamps. Although existing methods can implicitly capture such correlations by stacking multiple spatial-temporal layers, the resulting multi-hop propagation may increase the effective resistance between joint-time nodes \cite{black2023understandinger,li2025unified} and exacerbate the risk of over-squashing \cite{marisca2025oversquashing}, potentially compressing critical spatial-temporal information.

Another challenge in spatial-temporal modelling arises from the heterogeneous and time-varying kinematic synergies of human motion~\cite{dounskaia2010control,huang2021commonken}. The relative importance of spatial, temporal, and cross-joint cross-time interactions varies across joints, time steps, and actions. For example, during walking, lower-body joints often exhibit strong structural coordination, whereas torso motion tends to evolve more smoothly over time. However, existing methods usually apply shared spatial-temporal modelling across all joint-time tokens, without the ability to adapt to action-specific dynamics. Such a fixed allocation may therefore limit robustness in capturing fine-grained and action-specific joint behaviour.

In this paper, we propose MASTR, a novel \textbf{M}ulti-relational \textbf{A}daptive \textbf{S}patial-\textbf{T}emporal graph \textbf{R}easoning framework for 3D human pose estimation. MASTR introduces a Multi-Relational Spatial-Temporal Experts (MRSTE) module, which models joint-time tokens over three complementary relational structures within a unified graph formulation. Specifically, MRSTE comprises three Graph Convolutional Network (GCN)~\cite{kipf2016GCN}-based experts: \textbf{(1)} a spatial expert that captures intra-frame skeletal relations over the human kinematic graph, \textbf{(2)} a temporal expert that models inter-frame motion dependencies using dual temporal graphs with short- and long-range receptive fields, and \textbf{(3)} a spatial-temporal expert that establishes direct CJCT correlations through a Kronecker-structured spatial-temporal graph~\cite{eschenhagen2023kronecker}. We further introduce an Adaptive Spatial-Temporal Expert Routing (ASTER) module that performs token-wise adaptive routing over the three spatial-temporal modelling experts. As illustrated in the top row of Figure~\ref{fig:teaser}, ASTER adaptively modulates the relative weights of spatial, temporal, and CJCT correlations according to action-specific motion dynamics. Experiments on Human3.6M \cite{h36m} and MPI-INF-3DHP \cite{3dhp} show that MASTR achieves strong performance while maintaining high efficiency. Our contributions are:
\begin{itemize}
    \item We introduce \textbf{MASTR}, a Multi-relational Adaptive Spatial-Temporal graph Reasoning framework for 3D human pose estimation that achieves strong accuracy with high computational efficiency.
    \item We propose the MRSTE module, consisting of three graph-based experts: a skeleton-constrained spatial expert capturing intra-frame skeletal relations, a temporal expert capturing motion dynamics across frames, and a spatial-temporal expert enabling direct CJCT correlations.
    \item We propose ASTER, a token-wise adaptive routing mechanism that adaptively weights spatial, temporal, and spatial-temporal experts according to action-specific joint-time dynamics.
\end{itemize}

\section{Related Work}
\label{sec:related}
\subsection{Spatial-Temporal Modelling}

Effective spatial-temporal modelling is fundamental to 3D human pose estimation. Transformer-based approaches \cite{vaswani2017attention} have become dominant due to their strong ability to capture long-range dependencies. PoseFormer \cite{zheng2021poseformer} employs separate spatial and temporal Transformer modules to model joint interactions within each frame and temporal dependencies across frames. PoseFormerV2 \cite{zhao2023poseformerv2} models long sequences in the frequency domain, enlarging the receptive field and improving noise robustness. MixSTE \cite{zhang2022mixste} alternately stacks spatial and temporal Transformer blocks, explicitly modelling joint trajectories across time, while MotionBERT \cite{zhu2023motionbert} leverages a dual-stream Transformer with large-scale pretraining to learn unified representations. Despite their success, pure Transformer architectures lack explicit inductive bias for skeletal topology. To this end, hybrid GNN-Transformer frameworks have been proposed. For example, KTPFormer \cite{peng2024ktpformer} and MotionAGFormer \cite{mehraban2024motionagformer} incorporate kinematic priors and GNN-Transformer fusion to enhance structural modelling. Moreover, Mamba-based methods \cite{huang2025posemamba} have emerged as an alternative, using state-space models to capture long-range dependencies with linear complexity. However, conventional methods often rely on factorised spatial-temporal modelling, neglecting explicit CJCT interactions and lacking adaptive graph reasoning for action-specific dependencies. In this paper, we propose a spatial-temporal framework to address these challenges.

\begin{figure*}[t]
\centering
  \includegraphics[width=\linewidth]{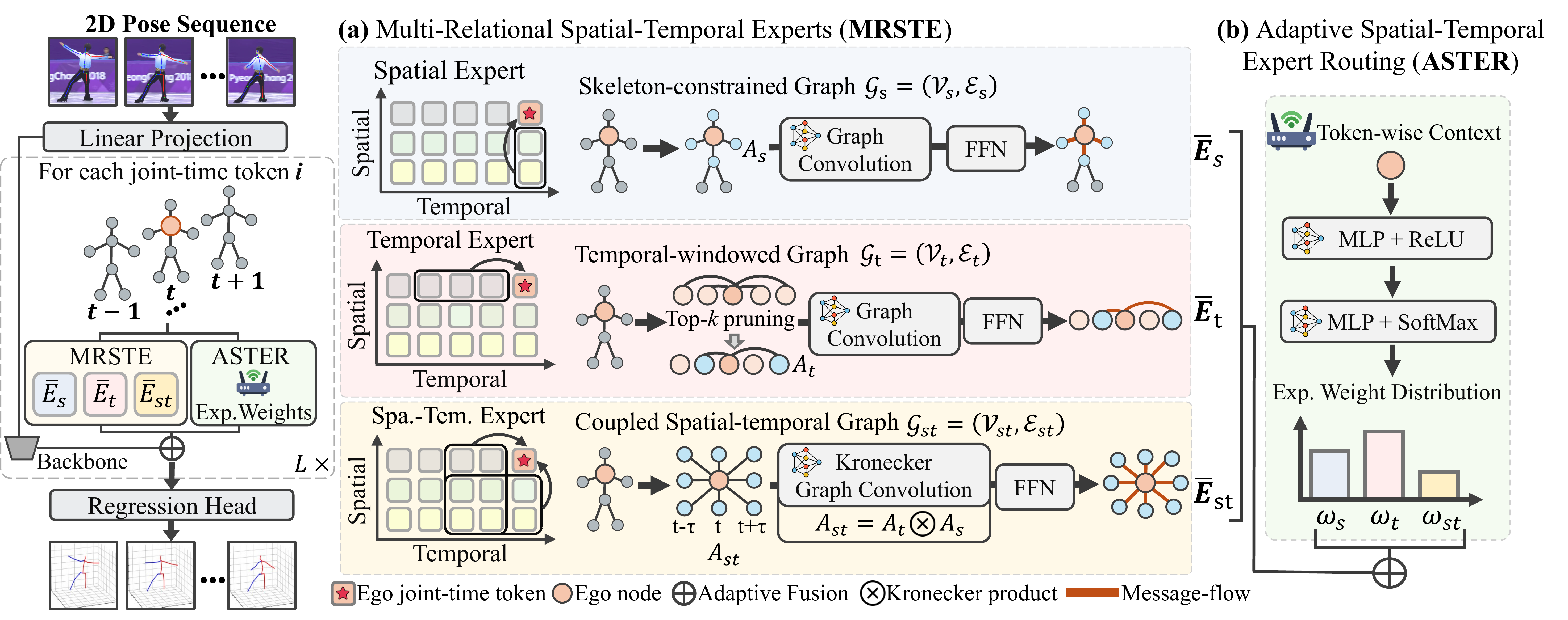}
  \caption{Overview architecture of MASTR. (a) MRSTE. Three graph-based experts process each ego joint-time token. The spatial expert models intra-frame skeletal dependencies through graph convolution over the human kinematic topology. The temporal expert constructs windowed top-$k$ temporal graphs with dual receptive ranges and degree-aware fusion to capture short- and long-range motion dependencies. The spatial-temporal expert enables direct one-hop CJCT correlations through a Kronecker-structured propagation. (b) ASTER. A token-wise soft router predicts mixture weights to adaptively fuse the outputs of the three experts for each joint-time token.}
  \label{fig:overview}
\end{figure*}

\subsection{Mixture-of-Experts}
Mixture-of-Experts (MoE) improves model capacity through conditional routing with limited computational overhead \cite{lee2024testam,mu2025comprehensiveMOEreview,MOE_survey}. It has been widely adopted in computer vision \cite{riquelme2021scaling,wang2020deepmixoe} and graph representation learning \cite{abu2020nMOE,hu2021graphMOEClass,kim2023learningmoe}. Early methods, including Switch Transformer \cite{fedus2022switch}, GShard \cite{lepikhin2020gshard}, and GLaM \cite{du2022glam}, replaced Transformer MLP layers with top-$k$ routed experts to scale model capacity efficiently. Later works introduced structurally specialised experts with task-specific inductive biases \cite{wang2023graphMOE,lee2024testam,li2025VITE}. Recent studies further explore adaptive top-$p$ routing \cite{hu2025timefilter,jin2025moesparsity,li2025VITE} and soft routing for continuous expert weighting \cite{puigcerver2023softmoe,muqeeth2023softrouting,zhong2024lory}. In this paper, ASTER introduces a token-wise adaptive routing mechanism that adaptively fuses all three structurally specialised experts according to action-specific joint-time dynamics.

\section{Methodology}
\label{sec:method}

\subsection{Overall Structure}

3D human pose estimation aims to recover 3D joint coordinates from 2D keypoint sequences. Let $\mathbf{X} \in \mathbb{R}^{T \times J \times C_{in}}$ denote the input 2D skeleton sequence. The objective is to predict the corresponding 3D pose sequence $\mathbf{Y} \in \mathbb{R}^{T \times J \times C_{out}}$ by learning a mapping $f_\theta$ such that $\mathbf{Y} = f_\theta(\mathbf{X})$.

In this work, we propose MASTR, a framework for 3D human pose estimation. The overall architecture is illustrated in Figure \ref{fig:overview}. 
Given a sequence of 2D pose observations $\mathbf{X} \in \mathbb{R}^{T \times J \times C_{in}}$, we first obtain the input representation $\mathbf{X}_{in} = \varphi(\mathbf{X}) + \mathbf{P}_{\text{pos}}$, where $\varphi(\cdot)$ denotes a learnable linear embedding and $\mathbf{P}_{\text{pos}}$ is a positional encoding. The core of MASTR consists of $L$ stacked encoder layers, each comprising two components: the proposed \textbf{MRSTE} module and the \textbf{ASTER} module. MRSTE performs multi-relational joint-time modelling by introducing three graph-based experts in parallel: a spatial expert capturing intra-frame skeletal relations, a temporal expert modelling inter-frame motion dependencies along joint trajectories, and a spatial-temporal expert that explicitly models CJCT interactions. ASTER then performs token-wise adaptive routing to adaptively weight the spatial, temporal, and spatial-temporal experts according to action-specific joint dynamics.

\subsection{Multi-Relational Spatial-Temporal Experts}
\label{sec:mrste}
We describe a generic MRSTE layer shown in Figure \ref{fig:overview} (\textbf{a}) and omit the layer index for clarity. Let $\mathbf{H}=[\mathbf{h}_{t,j}]_{t=1..T,\;j=1..J}\in\mathbb{R}^{T\times J\times D}$ denote the input joint-time token grid, where each token is indexed by $i\triangleq(t,j)$. For each token $i$, three expert features are computed in parallel:
\begin{equation}
\mathbf{E}_{r}^{i}
=\mathcal{F}_r\!\left(\mathbf{H};\mathcal{G}_{r}^{i}\right),
\quad r\in\{s,t,st\},
\end{equation}
where $\mathcal{F}_r$ is the expert-specific message passing operator, and $\mathcal{G}_{r}^{i}$ denotes the relation-specific ego graph induced for token $i$. Specifically, $\mathcal{G}_{s}^{i}$, $\mathcal{G}_{t}^{i}$, and $\mathcal{G}_{st}^{i}$ correspond to spatial, temporal, and spatial-temporal graph centred at token $i$.

\subsubsection{Spatial Expert}
\label{sec:mrste_spatial}

Existing spatial modelling strategies typically rely on either dense self-attention over all joints \cite{zhang2022mixste,li2022mhformer,liu2025tcpformer} or hybrid GNN-Transformer designs \cite{peng2024ktpformer}. While effective, dense attention treats all joint pairs uniformly and incurs quadratic complexity. In contrast, the proposed spatial expert adopts a skeleton-constrained spatial graph operator that restricts message passing to anatomically connected joints, providing a structural prior with linear complexity.

Specifically, for token $i=(t,j)$, we introduce a spatial ego graph $\mathcal{G}_{s}^{i}=\big(\mathcal{V}_{s}^{i},\mathcal{E}_{s}^{i}\big)$, where $\mathcal{V}_{s}^{i}=\{v_{t,k}\mid k=1,\dots,J\}$ collects all joint tokens at the same frame $t$ as token $i$, and $\mathcal{E}_{s}^{i}=\{(v_{t,j},v_{t,k})\mid k\in\mathcal{N}_{\text{skel}}(j)\}$ specifies the spatial edges connecting joint $j$ to its skeletal neighbours at frame $t$. Spatial message passing on $\mathcal{G}_{s}^{i}$ is then defined as
\begin{equation}
\mathbf{m}_{s}^{i}
= \sum_{k\in\mathcal{N}_{\text{skel}}(j)}\hat{\mathbf{A}}_{s}[j,k]\,\mathbf{h}_{t,k}\mathbf{W}_{s}^{V},
\end{equation}
\begin{equation}
\mathbf{E}_{s}^{i}=\sigma\!\left(\mathbf{h}_{t,j}+\mathrm{BatchNorm}\!\left(\mathbf{m}_{s}^{i}+\mathbf{h}_{t,j}\mathbf{W}_{s}^{U}\right)\right),
\end{equation}
where $\hat{\mathbf{A}}_{s}$ is the normalised spatial adjacency matrix according to the skeleton edge set, $\sigma$ is the activation function, and $\mathbf{W}_{s}^{U},\mathbf{W}_{s}^{V}$ are learnable projections.

\subsubsection{Temporal Expert}
\label{sec:mrste_temporal}
Rather than using a fully connected temporal graph, we adopt a token-centred sparse operator, where each joint-time token aggregates information from the top-$k$ most similar frames within a local window. Since a single receptive field is insufficient to capture both short- and long-range motion dependencies, we use two temporal ranges and fuse them through a degree-aware gate. High-degree joints often act as stable structural anchors, whereas low-degree joints exhibit greater motion variability.

For each joint-time token $i=(t,j)$, we define its temporal ego graph as
$\mathcal{G}_{t}^{i}=\big(\mathcal{V}_{t}^{i},\mathcal{E}_{t}^{i}\big)$, where
$\mathcal{V}_{t}^{i}=\{v_{\tau,j}\mid \tau\in\mathcal{W}(t)\}$ denotes temporal tokens of joint $j$ inside the window containing frame $t$, and
$\mathcal{E}_{t}^{i}=\{(v_{t,j},v_{\tau,j})\mid \tau\in\mathcal{N}_{\text{top-}k}(t,j)\}$.
Here, $\mathcal{N}_{\text{top-}k}(t,j)$ denotes the index set of the top-$k$ most similar temporal tokens to $(t,j)$ within the same window, where similarity is computed from token features. The temporal adjacency matrix $\mathbf{A}_{t}^{i}$ is constructed according to the edge set $\mathcal{E}_{t}^{i}$ and subsequently normalised to obtain $\hat{\mathbf{A}}_{t}^{i}$. Temporal message passing on $\mathcal{G}_{t}^{i}$ is then defined as 
\begin{equation}
\mathbf{m}_{t}^{i}
=
\sum_{\tau\in\mathcal{N}_{\text{top-}k}(t,j)}
\hat{\mathbf{A}}_{t}^{i}[t,\tau]\,
\mathbf{h}_{\tau,j}\mathbf{W}_{t}^{V},
\end{equation}
\begin{equation}
\tilde{\mathbf{E}}_{t}^{i}
=
\sigma\!\left(
\mathbf{h}_{t,j}
+
\mathrm{BatchNorm}\!\left(
\mathbf{m}_{t}^{i}
+
\mathbf{h}_{t,j}\mathbf{W}_{t}^{U}
\right)
\right),
\end{equation}
where $\mathbf{W}_{t}^{U}$ and $\mathbf{W}_{t}^{V}$ are learnable projections. For each joint-time token, we introduce two temporal graphs with different window sizes, corresponding to short-range ($L$) and long-range ($H$) temporal dependencies, producing $\tilde{\mathbf{E}}_{t,H}^{i}$ and $\tilde{\mathbf{E}}_{t,L}^{i}$. A degree-aware gate computes fusion weights $\alpha_H^{i}$ and $\alpha_L^{i}$ conditioned on the skeletal degree of joint $j$, adaptively balancing short- and long-range modelling. The output is
\begin{equation}
\mathbf{E}_{t}^{i}
=
\alpha_H^{i}\tilde{\mathbf{E}}_{t,H}^{i}
+
\alpha_L^{i}\tilde{\mathbf{E}}_{t,L}^{i}.
\end{equation}

\subsubsection{Spatial-Temporal Expert}
\label{sec:mrste_st}

\begin{figure}[t]
\centering
\includegraphics[width=\linewidth]{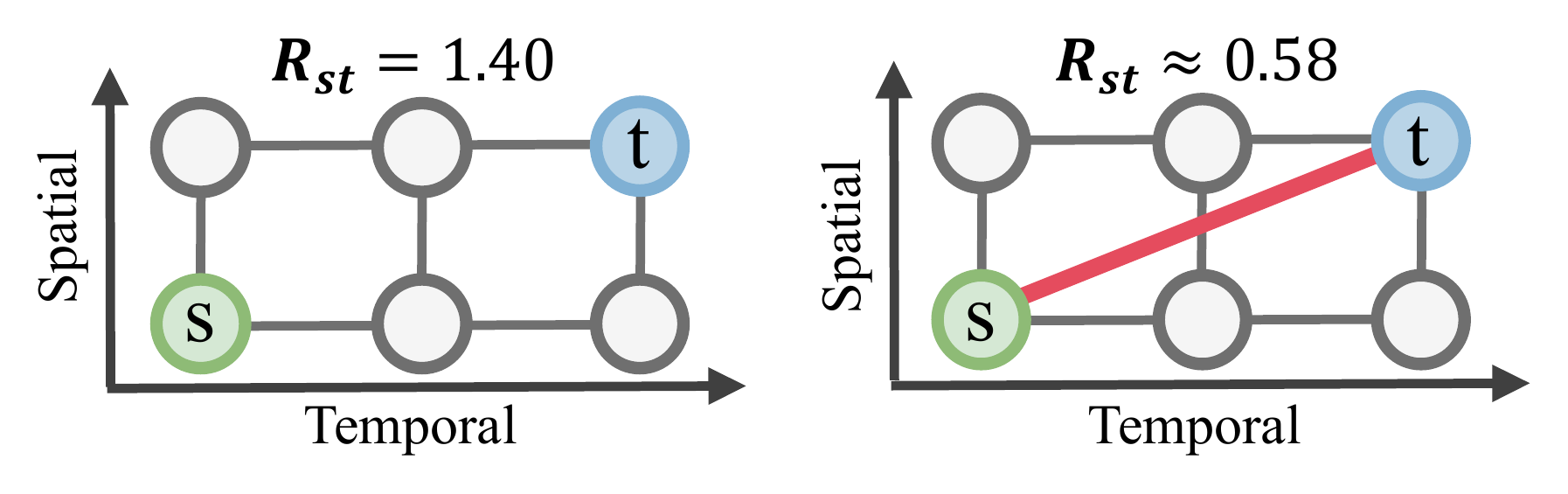}
\caption{Comparison of effective resistance ($R_{st}$) between factorised spatial-temporal modelling (left, $R_{st}=1.40$) and the proposed coupled spatial-temporal structure (right, $R_{st}\approx0.58$). 
Lower effective resistance indicates stronger connectivity and more efficient CJCT message propagation.}
\label{fig:st_resistance}
\end{figure}

Spatial and temporal experts model complementary yet factorised relations, where interactions are propagated either across joints within a frame or across time for a fixed joint. Although stacking such operators can implicitly transmit CJCT dependencies, interactions between distant joint-time tokens remain multi-hop and indirect. To better characterise this limitation, we quantify the structural connectivity between two tokens $s$ and $t$ using the \emph{effective resistance}:
\begin{equation}
R_{st} = (e_s - e_t)^\top L^{+}(e_s - e_t),
\end{equation}
where $L$ is the graph Laplacian and $L^{+}$ its pseudoinverse. A larger $R_{st}$ indicates weaker connectivity and increased difficulty in long-range propagation. As shown in Figure \ref{fig:st_resistance} (left), factorised modelling yields higher effective resistance, whereas introducing a spatial-temporal shortcut significantly reduces $R_{st}$, indicating improved structural connectivity. We therefore design a spatial-temporal expert that enables one-hop CJCT aggregation through unified message passing, alleviating information bottlenecks.

For each joint-time token $i=(t,j)$, we define a coupled ego graph
$\mathcal{G}_{st}^{i}=\big(\mathcal{V}_{st}^{i},\mathcal{E}_{st}^{i}\big)$,
which explicitly captures CJCT interactions centred at token $(t,j)$. 
The vertex set is defined as
$
\mathcal{V}_{st}^{i}
=\{v_{\tau,k}\mid \tau\in\mathcal{N}_{\text{temp}}(t),\ k\in\mathcal{N}_{\text{skel}}(j)\},
$ collecting spatial neighbours of joint $j$ across its temporal neighbourhood. 
The spatial-temporal edge set
$
\mathcal{E}_{st}^{i}
=\{(v_{t,j},v_{\tau,k})\mid \tau\in\mathcal{N}_{\text{temp}}(t),\ k\in\mathcal{N}_{\text{skel}}(j)\},
$
defines an ego graph centred at $(t,j)$ over this spatial-temporal region. 
Here, $\mathcal{N}_{\text{temp}}(t)$ is the temporal neighbourhood within temporal receptive field.

Let $\hat{\mathbf{A}}_{s}$ and $\hat{\mathbf{A}}_{t}$ denote the normalized spatial and temporal adjacency matrices built via spatial-temporal edge set.
We model coupled spatial-temporal propagation with a Kronecker-structured operator:

\begin{equation}
\begin{aligned}
\hat{\mathbf{A}}_{st}
&=
\hat{\mathbf{A}}_{t}\otimes\hat{\mathbf{A}}_{s}, \\
\hat{\mathbf{A}}_{st}\bigl[(t,j),(\tau,k)\bigr]
&=
\hat{\mathbf{A}}_{t}[t,\tau]\,
\hat{\mathbf{A}}_{s}[j,k].
\end{aligned}
\end{equation}
This implies that token $(t,j)$ is directly connected to $(\tau,k)$ whenever
$\tau\in\mathcal{N}_{\text{temp}}(t)$ and $k\in\mathcal{N}_{\text{skel}}(j)$,
enabling single-hop aggregation from all CJCT neighbours.
The token-wise message of spatial-temporal expert is therefore:
\begin{equation}
\mathbf{m}_{st}^{i}
=
\sum_{\tau\in\mathcal{N}_{\text{temp}}(t)}
\sum_{k\in\mathcal{N}_{\text{skel}}(j)}
\hat{\mathbf{A}}_{t}[t,\tau]\,
\hat{\mathbf{A}}_{s}[j,k]\,
\bar{\mathbf{h}}_{\tau,k}\mathbf{W}_{st}^{V},
\end{equation}
\begin{equation}
\mathbf{E}_{st}^{i}
=
\mathbf{h}_{t,j}
+
\sigma\!\left(
\mathrm{LayerNorm}\!\left(
\mathbf{m}_{st}^{i}
+
\bar{\mathbf{h}}_{t,j}\mathbf{W}_{st}^{U}
\right)
\right),
\end{equation}
where $\bar{\mathbf{h}}_{\tau,k}
=\mathrm{LayerNorm}(\mathbf{h}_{\tau,k})$. 
Using Kronecker factorisation, we sequentially apply $\hat{\mathbf{A}}_{s}$ and $\hat{\mathbf{A}}_{t}$ without constructing the $(TJ)\times(TJ)$ matrix, reducing adjacency storage from $\mathcal{O}(T^2J^2)$ to $\mathcal{O}(T^2+J^2)$.
\subsection{Adaptive Spatial-Temporal Expert Routing}
\label{sec:aster}

Conventional sparse MoE routing strategies (e.g., top-$k$ selection) are typically designed for large pools of homogeneous experts (e.g., MLP layers), where only a small subset is activated per token. In our setting, however, the expert set is small and structurally heterogeneous, comprising spatial, temporal, and spatial-temporal experts that encode complementary inductive biases. We therefore introduce token-wise adaptive routing, which assigns continuous weights to all experts for each joint-time token, as shown in Figure~\ref{fig:overview}\textbf{(b)}. Given token $i=(t,j)$ with feature $\mathbf{h}_{t,j}$, the router takes as input the concatenation of the token feature, its spatial context (joint-wise mean at frame $t$), and its temporal context (frame-wise mean for joint $j$):
\begin{equation}
\begin{gathered}
\mathbf{u}^{i}
=
\left[
\mathbf{h}_{t,j};
\frac{1}{J}\sum_{k=1}^{J}\mathbf{h}_{t,k};
\frac{1}{T}\sum_{\tau=1}^{T}\mathbf{h}_{\tau,j}
\right], \\
\boldsymbol{\omega}^{i}
=
\mathrm{Softmax}\!\big(\mathrm{MLP}(\mathbf{u}^{i})\big).
\end{gathered}
\end{equation}
where $\boldsymbol{\omega}^{i}=[\omega_s^{i},\omega_t^{i},\omega_{st}^{i}]$ denotes token-wise routing weights over the three experts.
Before routing aggregation, each expert output is refined by an expert-specific lightweight feed forward network (FFN) block, yielding $\bar{\mathbf{E}}_{s}^{i}$, $\bar{\mathbf{E}}_{t}^{i}$, and $\bar{\mathbf{E}}_{st}^{i}$.
The routed expert representation is computed token-wisely as
\begin{equation}
\begin{gathered}
\mathbf{H}_{\text{expert}}^{i}
=
\omega_s^{i}\bar{\mathbf{E}}_{s}^{i}
+\omega_t^{i}\bar{\mathbf{E}}_{t}^{i}
+\omega_{st}^{i}\bar{\mathbf{E}}_{st}^{i}, \\
\mathbf{H}_{\text{expert}}
=
\{\mathbf{H}_{\text{expert}}^{i}\}_{i=(t,j)}.
\end{gathered}
\end{equation}
Following~\cite{liu2025tcpformer,mehraban2024motionagformer}, we keep the original spatial-temporal backbone branch in parallel and adaptively fuse with $\mathbf{H}_{\text{expert}}$ to obtain the layer output. Finally, a linear regression head~\cite{liu2025tcpformer} is employed to predict the final output $\mathbf{Y}$.

\subsection{Learning Objectives}

Following prior work~\cite{liu2025tcpformer}, we train the model in an end-to-end manner. The final loss is:
\begin{equation}
\mathcal{L}
=
\mathcal{L}_{\mathrm{mpjpe}}
+\lambda_{s}\mathcal{L}_{\mathrm{nmpjpe}}
+\lambda_{v}\mathcal{L}_{\mathrm{vel}}
+\lambda_{d}\mathcal{L}_{\mathrm{diff}}
+\lambda_{lb}\mathcal{L}_{\mathrm{lb}},
\end{equation}
where $\mathcal{L}_{\mathrm{mpjpe}}$ denotes MPJPE, $\mathcal{L}_{\mathrm{nmpjpe}}$ denotes normalised MPJPE, $\mathcal{L}_{\mathrm{vel}}$ is the velocity loss, and $\mathcal{L}_{\mathrm{diff}}$ is a temporal smoothness loss \cite{liu2025tcpformer}. To prevent expert dominance, we introduce a load-balancing regularisation:
\begin{equation}
\mathcal{L}_{\mathrm{lb}}
=
\sum_{r=1}^{K}
\left(\bar{\omega}_{r}-\frac{1}{K}\right)^2,
\qquad
\bar{\omega}_{r}
=
\frac{1}{|\Omega|}
\sum_{i\in\Omega}\omega_{r}^{i},
\end{equation}
where $K$ is the number of experts and $\Omega$ is the set of all tokens in a batch, and $\omega_{r}^{i}$ is the routing weight assigned to expert $r$ for token $i$. In our implementation, we set $\lambda_{s}=0.5$, $\lambda_{v}=20$, $\lambda_{d}=0.5$, and $\lambda_{lb}=0.01$.

\section{Experiments}
\label{experiment}
\subsection{Datasets and Evaluation Metrics}
We evaluate our method on two widely used 3D human pose estimation benchmarks: Human3.6M \cite{h36m} and MPI-INF-3DHP \cite{3dhp}. 

\noindent\textbf{Human3.6M} is a large-scale indoor motion capture dataset containing 3.6M images of 11 actors performing 15 activities. Following common practice \cite{mehraban2024motionagformer,liu2025tcpformer,peng2024ktpformer}, we train on subjects 1, 5, 6, 7, and 8, and test on subjects 9 and 11. We report MPJPE and P-MPJPE.

\noindent\textbf{MPI-INF-3DHP} is a widely used benchmark for evaluating generalisation in 3D human pose estimation. It includes multi-view indoor and outdoor sequences with diverse motions and challenging conditions. Following \cite{mehraban2024motionagformer,liu2025tcpformer,peng2024ktpformer}, we report MPJPE, PCK, and AUC.

\begin{table*}[t]
\setlength{\tabcolsep}{1.5mm}
\centering
\fontsize{9}{10}\selectfont
\begin{tabular}{l|c|cc|cc|cccc}
\toprule
\textbf{Method} & \textbf{Year} & \textbf{CE} & $\mathbf{T}$
& \textbf{Params} & \textbf{MACs}
& \textbf{MACs/frame$\downarrow$}
& \textbf{MPJPE}$\downarrow$
& \textbf{P-MPJPE}$\downarrow$
& \textbf{MPJPE}$^{*}\downarrow$ \\
\midrule

MixSTE & 2022 & \xmark & 243 & 33.6M & 139.0G & 572M & 40.9 & 32.6 & 21.6 \\

P-STMO & 2022 & \cmark & 243 & 6.2M & 0.7G & 740M & 42.8 & 34.4 & 29.3 \\

GLA-GCN & 2023 & \cmark & 243 & 1.3M & 1.5G & 1556M & 44.4 & 34.8 & 21.0 \\
PoseFormerV2 & 2023 & \cmark & 243 & 14.3M & 0.5G & 528M & 45.2 & 35.6 & - \\
MotionBERT & 2023 & \xmark & 243 & 42.3M & 174.8G & 719M & 39.2 & 32.9 & 17.8 \\

MotionAGFormer & 2024 & \xmark & 243 & 19.0M & 78.3G & 322M & 38.4 & 32.5 & 17.3 \\

KTPFormer & 2024 & \xmark & 243 & 33.7M & 69.5G & \underline{286}M & 40.1 & 31.9 & 19.0 \\

TCPFormer & 2025 & \xmark & 243 & 35.1M & 109.2G & 449M & 37.9 & 31.7 & 15.5 \\

PoseMamba & 2025 & \xmark & 243 & 26.5M & 109.9G & 452M & \underline{37.1} & \underline{31.5} & \underline{14.8} \\ 
H2OT & 2025 & \xmark & 243 & 11.7M & 38.9G & - & 38.5 & - & - \\
LK3DHPE & 2026 & \xmark & 243 & - & - & - & 39.4 & - & -  \\ 

\midrule
\textbf{MASTR (Ours)} & -- & \xmark & 243 & 15.8M & 65.0G & \textbf{267}M & \textbf{37.0} & \textbf{31.2} & \textbf{14.3} \\
\bottomrule
\end{tabular}

\caption{Results on Human3.6M under MPJPE and P-MPJPE, reported in millimeters. CE denotes centre-frame prediction, and $T$ is the number of input frames. MACs/frame denotes the number of multiply--accumulate operations per output frame. MPJPE$^{*}$ denotes results using ground-truth 2D poses as input. Bold/underlined values indicate the best and second-best results.}
\label{tab:human36m}
\end{table*}

\begin{table}[t]
\centering
\setlength{\tabcolsep}{0.8mm}
\renewcommand{\arraystretch}{1.08}
\fontsize{9}{10}\selectfont

\begin{tabular}{l|c|cc|ccc}
\toprule
\textbf{Method}
& \textbf{Year}
& \textbf{CE}
& $\mathbf{T}$
& \textbf{PCK}$\uparrow$
& \textbf{AUC}$\uparrow$
& \textbf{MPJPE}$\downarrow$ \\
\midrule

MixSTE & 2022 & \xmark & 27 & 94.4 & 66.5 & 54.9 \\

P-STMO & 2022 & \cmark & 81 & 97.9 & 75.8 & 32.2 \\

GLA-GCN & 2023 & \cmark & 81 & 98.5 & 79.1 & 27.7 \\
PoseFormerV2 & 2023 & \cmark &  81 & 97.9 & 78.8 & 27.8 \\
MotionAGFormer & 2024 & \xmark & 81 & 98.2 & 85.3 & 16.2 \\

KTPFormer & 2024 & \xmark & 81 & 98.9 & 85.9 & 16.7 \\

TCPFormer & 2025 & \xmark & 81 & 99.0 & \underline{87.7} & 15.0 \\

PoseMamba & 2025 & \xmark & 81 & - & - & \underline{14.5} \\
H2OT & 2025 & \xmark & 81 & \underline{99.1} & 85.2 & 18.0 \\
LK3DHPE & 2026 & \xmark & 81 & 98.1 & 78.3 & 29.3 \\

\midrule
\textbf{MASTR (Ours)} & -- & \xmark & 81 & \textbf{99.3} & \textbf{89.3} & \textbf{13.9} \\
\bottomrule
\end{tabular}

\caption{Results on MPI-INF-3DHP. CE denotes centre-frame prediction, and $T$ denotes number of frames. Bold/underlined values indicate the best and second-best results.}
\label{tab:3dhp}
\end{table}

\subsection{Comparison with State-of-the-art Methods}
In this section, we conduct quantitative comparisons with state-of-the-art methods, including Transformer- and graph-based approaches such as MixSTE \cite{zhang2022mixste}, P-STMO \cite{shan2022pstmo}, GLA-GCN \cite{yu2023glagcn}, PoseFormerV2 \cite{zhao2023poseformerv2}, MotionBERT \cite{zhu2023motionbert}, MotionAGFormer \cite{mehraban2024motionagformer}, KTPFormer \cite{peng2024ktpformer}, H2OT \cite{li2025h2ot}, and TCPFormer \cite{liu2025tcpformer}, the Mamba-based PoseMamba \cite{huang2025posemamba}, and the language-model-based LK3DHPE \cite{wu2026LK3DHPE}.

\noindent\textbf{Results on the Indoor Human3.6M.} Table~\ref{tab:human36m} compares MASTR with state-of-the-art methods on Human3.6M. MASTR achieves the best results across all accuracy metrics, while using the lowest reported MACs/frame. Compared with TCPFormer~\cite{liu2025tcpformer}, which uses a related spatial-temporal encoder design, MASTR reduces MPJPE and P-MPJPE by 2.4\% and 1.6\%, respectively, and lowers MACs/frame by 40.5\%. Compared with PoseMamba~\cite{huang2025posemamba}, MASTR improves all reported accuracy metrics while using 40.4\% fewer parameters and 40.9\% fewer MACs/frame. MASTR also outperforms the recent language-model-based LK3DHPE~\cite{wu2026LK3DHPE} in MPJPE without requiring textual inputs or supervision, highlighting the effectiveness of pose-driven spatial-temporal reasoning.

\noindent\textbf{Results on the In-the-Wild MPI-INF-3DHP.}
To further evaluate the performance and robustness of MASTR under challenging in-the-wild conditions, we conduct experiments on MPI-INF-3DHP. As shown in Table~\ref{tab:3dhp}, our method achieves state-of-the-art performance across all evaluation metrics, including PCK, AUC, and MPJPE. Notably, several methods such as LK3DHPE \cite{wu2026LK3DHPE} that perform competitively on the relatively constrained Human3.6M dataset exhibit substantial performance degradation on MPI-INF-3DHP, whereas MASTR maintains consistently strong results. This demonstrates the robustness and generalisation ability of our method under diverse conditions.

\begin{table}[t]
\centering
\setlength{\tabcolsep}{4.5pt}
\renewcommand{\arraystretch}{1.08}
\fontsize{8.5}{9.5}\selectfont
\begin{tabular}{l|cc}
\toprule
\textbf{MRSTE Setting (Human3.6M)}
& \textbf{MPJPE}$\downarrow$
& \textbf{P-MPJPE}$\downarrow$ \\
\midrule
w/o All Experts
& 39.9 & 34.0 \\
w/o Spatial Graph Expert
& 37.6 & 31.7 \\
w/o Temporal Graph Expert
& 38.1 & 32.4 \\
w/o Spatial-Temporal Graph Expert
& 38.6 & 32.8 \\
\midrule
\textbf{Ours}
& \textbf{37.0}
& \textbf{31.2 } \\
\bottomrule
\end{tabular}
\caption{
Ablation of expert composition in MRSTE.
}
\label{tab:main_ablation}
\end{table}

\subsection{Ablation Studies and Analysis}

\noindent\textbf{Ablation Study on MRSTE.} Table~\ref{tab:main_ablation} evaluates the expert composition in MRSTE. Removing all experts leads to the largest degradation, confirming the benefit of expert-based relational modelling. Among the single-expert removals, removing the spatial-temporal graph expert causes a larger drop than removing the spatial graph expert, suggesting its importance for capturing CJCT correlations. Integrating all three experts achieves the best performance, confirming that they capture complementary spatial-temporal dependencies.

\noindent\textbf{Ablation Study on ASTER.}
Table~\ref{tab:aster_ablation} evaluates different routing configurations and granularities. The inferior results of top-1 and top-2 routing confirm the importance of keeping all three experts active, while adaptive weighting outperforms fixed weights by adaptively adjusting their contributions. Removing the load-balancing loss also degrades performance likely due to expert collapse. We further compare joint-wise and time-wise routing, which average the routing features along the temporal and joint dimensions, respectively. 
Both variants perform worse than token-wise routing, indicating that compressing either dimension limits the router's ability to capture fine-grained spatial-temporal dependencies. In contrast, token-wise routing preserves the joint-time structure for precise expert weighting.

\begin{table}[t]
\centering
\setlength{\tabcolsep}{4.5pt}
\renewcommand{\arraystretch}{1.08}
\fontsize{8.8}{9.8}\selectfont

\begin{tabular}{l|cc}
\toprule
\textbf{ASTER Setting (Human3.6M)}
& \textbf{MPJPE}$\downarrow$
& \textbf{P-MPJPE}$\downarrow$ \\
\midrule
Top-1 Expert
& 37.9 & 32.9 \\
Top-2 Experts
& 37.4 & 32.5 \\
w/o Adaptive Routing
& 37.3 & 31.9 \\
w/o Load-Balancing Loss
& 37.7 & 32.7 \\
\midrule
Joint-wise Routing
& 37.3 & 32.3 \\
Time-wise Routing
& 37.9 & 32.5 \\
\midrule
\textbf{Ours}
& \textbf{37.0}
& \textbf{31.2} \\
\bottomrule
\end{tabular}

\caption{
Ablation of routing design in ASTER.
}
\label{tab:aster_ablation}
\end{table}

\begin{table}[t]
\centering
\setlength{\tabcolsep}{5.0pt}
\renewcommand{\arraystretch}{1.08}
\fontsize{8.8}{9.8}\selectfont

\begin{tabular}{l|cc}
\toprule
\textbf{Expert variant (Human3.6M)}
& \textbf{MPJPE}$\downarrow$
& \textbf{P-MPJPE}$\downarrow$ \\
\midrule
\multicolumn{3}{l}{\textit{Spatial Graph Expert}} \\
Full attention
& 37.7 & 32.3 \\
Point-wise MLP
& 38.1 & 32.6 \\
Skeleton GCN (\textbf{Ours})
& \textbf{37.0} & \textbf{31.2} \\
\midrule
\multicolumn{3}{l}{\textit{Temporal Graph Expert}} \\
Full-sequence modelling
& 37.9 & 32.9 \\
Degree-aware dual graph (\textbf{Ours})
& \textbf{37.0} & \textbf{31.2} \\
\midrule
\multicolumn{3}{l}{\textit{Spatial-Temporal Graph Expert}} \\
Decoupled spatial-temporal graph
& 38.3 & 32.7 \\
Coupled spatial-temporal graph (\textbf{Ours})
& \textbf{37.0} & \textbf{31.2} \\
\bottomrule
\end{tabular}
\caption{
Ablation studies on expert designs.
}
\label{tab:abl_expert_design}
\end{table}

\begin{figure*}[t]
\centering
\includegraphics[width=0.8\linewidth]{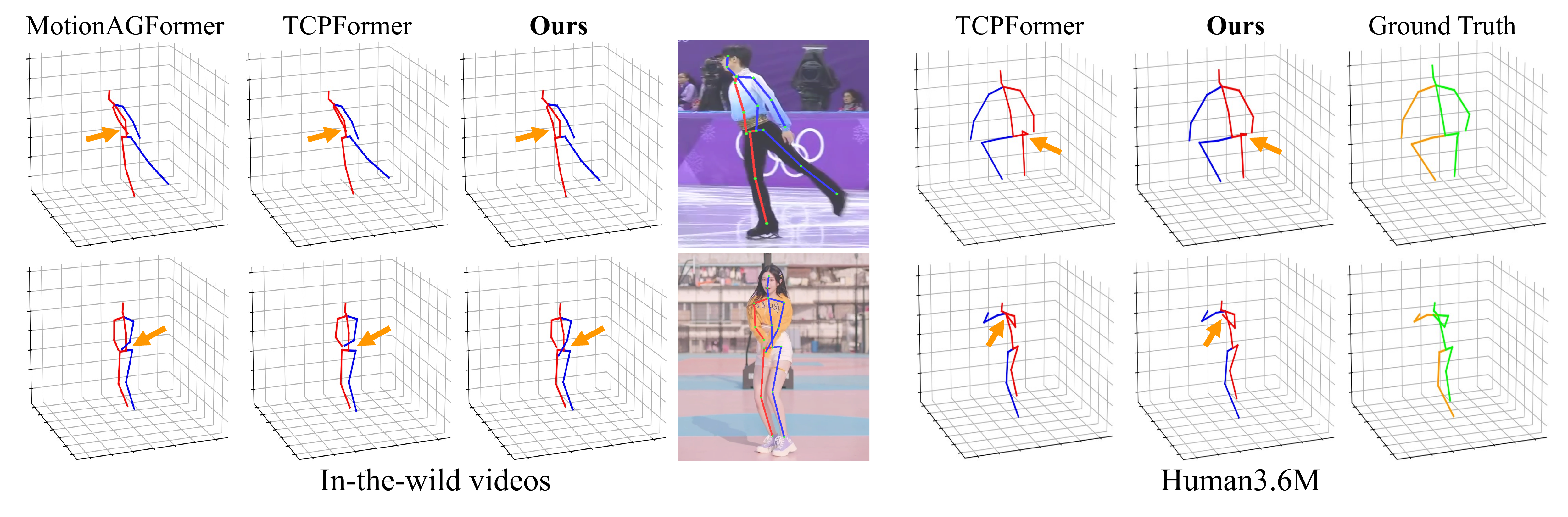} 
\caption{Qualitative comparison with MotionAGFormer \cite{mehraban2024motionagformer} and TCPFormer \cite{liu2025tcpformer} on in-the-wild videos (Left) and comparison with TCPFormer on Human3.6M (Right).}
\label{fig:quali_human36m}
\end{figure*}

\noindent\textbf{Ablation on Expert Designs.} Table~\ref{tab:abl_expert_design} evaluates alternative designs for the three experts by replacing one expert design at a time. For the spatial graph expert, Skeleton GCN outperforms full attention and point-wise MLP, indicating that explicitly using the human skeletal topology is more effective. For the temporal graph expert, the degree-aware dual graph improves over full-sequence modelling, showing the benefit of modelling motion dependencies with dual-range temporal contexts. For the spatial-temporal graph expert, the coupled graph performs better than the decoupled variant, suggesting the importance of modelling CJCT correlations.

\subsection{Qualitative Results and Discussions}
\noindent\textbf{Visualisation of Human Pose Estimation.}
Figure \ref{fig:quali_human36m} presents qualitative comparisons with MotionAGFormer \cite{mehraban2024motionagformer} and TCPFormer \cite{liu2025tcpformer} on in-the-wild videos. Overall, our method produces more plausible and temporally stable 3D poses, alleviating common failure cases such as limb misalignment and jitter.

\begin{figure}[t]
\centering
\includegraphics[width=0.95\columnwidth]{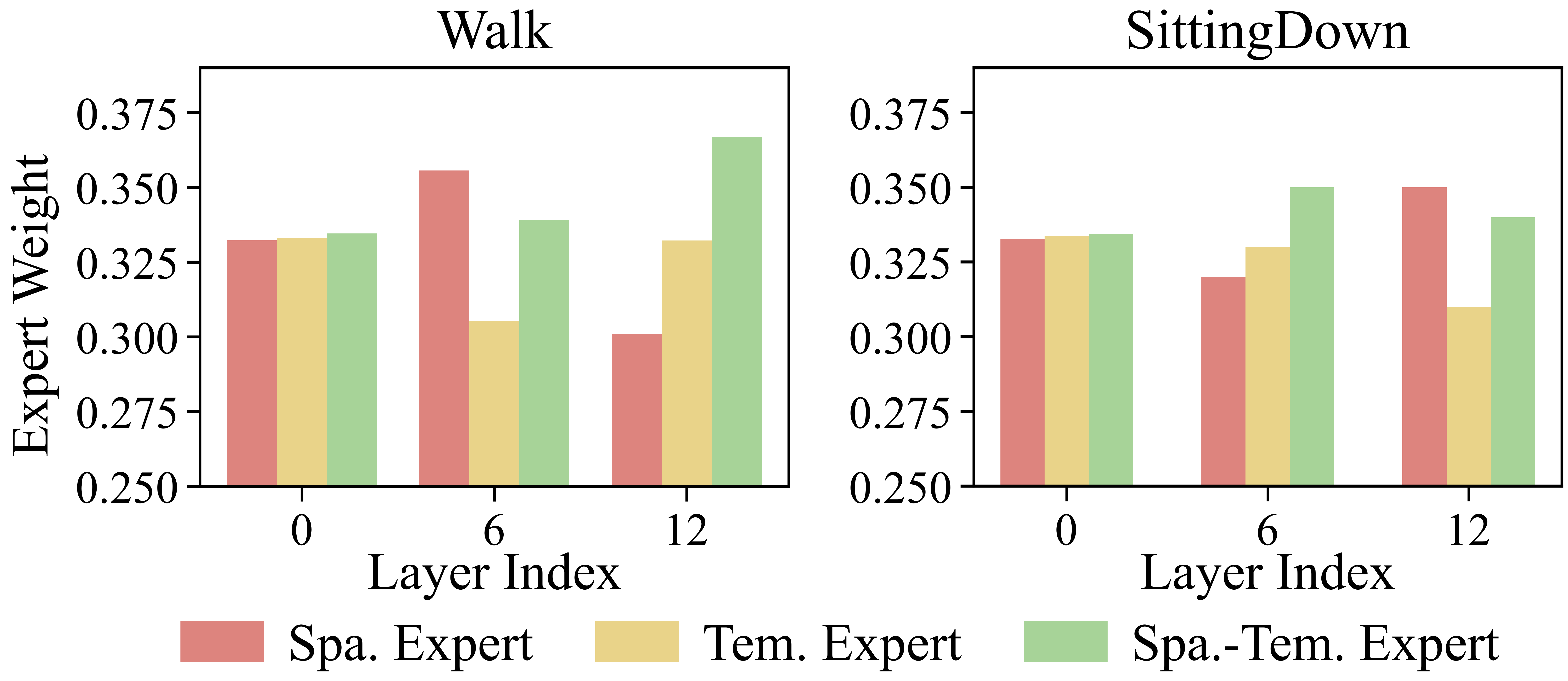} 
\caption{Evolution of expert weights across network depth.}
\label{fig:weight}
\end{figure}

\begin{figure}[t]
\centering
\includegraphics[width=0.95\columnwidth]{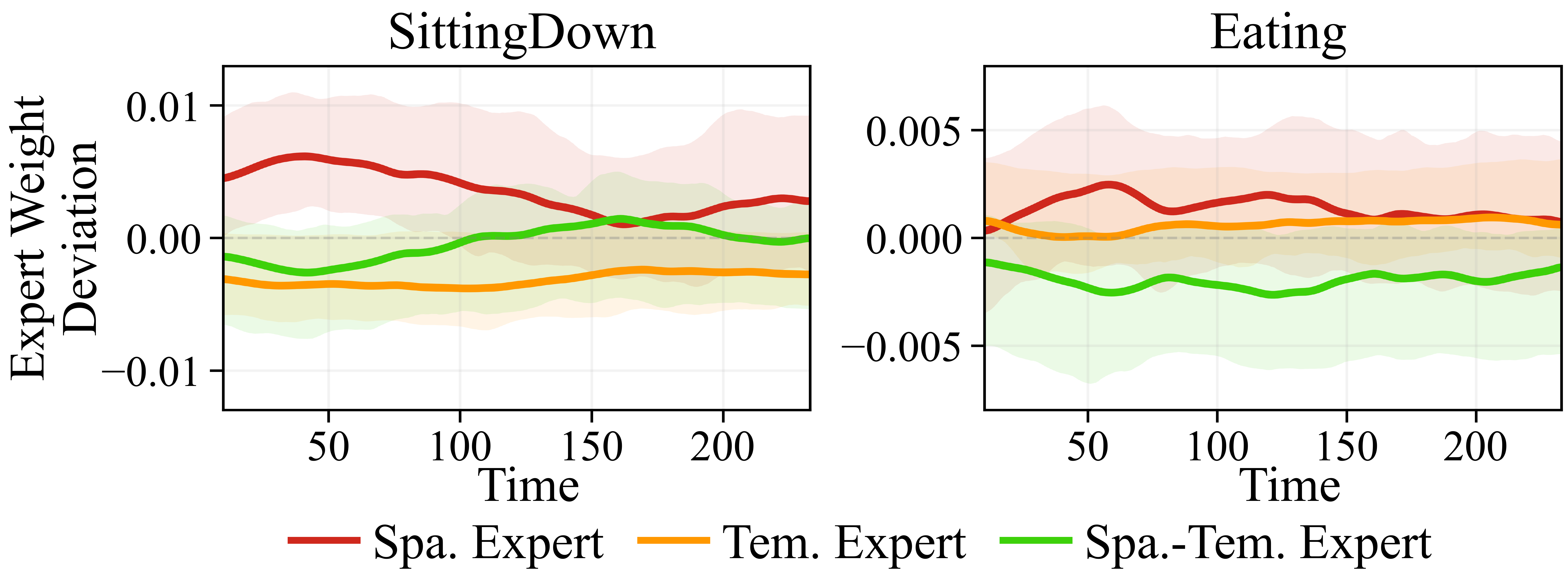} 
\caption{Temporal evolution of expert weight deviations.}
\label{fig:timeweights}
\end{figure}

\noindent\textbf{Layer-Wise Expert Weight Analysis.}
Figure~\ref{fig:weight} shows that expert weights are nearly uniform in early layers but gradually develop distinct action-dependent patterns. This indicates that MASTR learns hierarchical expert specialisation and adaptive expert collaboration across network depth.

\noindent\textbf{Temporal Evolution of Expert Weights.}
Figure~\ref{fig:timeweights} visualises the temporal evolution of expert-weight deviations for different actions. The three experts exhibit distinct and continuously changing contribution patterns over time, and their relative importance differs between actions.

\begin{figure}[t]
\centering
\includegraphics[width=\columnwidth]{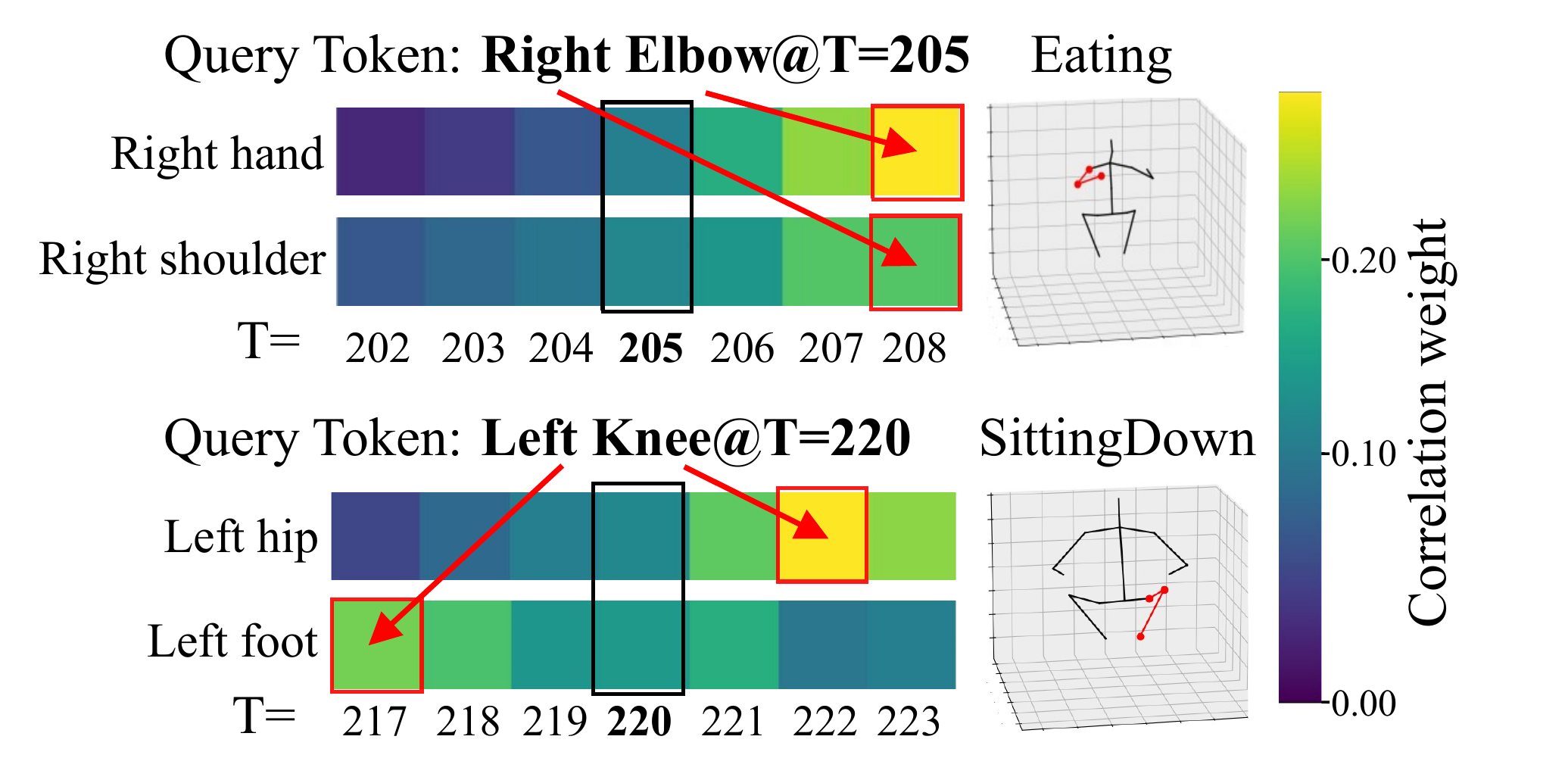} 
\caption{Visualisation of learned CJCT correlations.}
\label{fig:CJCT}
\end{figure}

\noindent\textbf{Visualisation of CJCT Correlations.} Figure~\ref{fig:CJCT} visualizes the learned correlations for representative joint-time query tokens. The strongest correlations may appear at different joints and different time steps, rather than being limited to the same joint or frame. These patterns illustrate explicit CJCT modelling across joints and time.

\begin{figure}[t]
\centering
\includegraphics[width=\columnwidth]{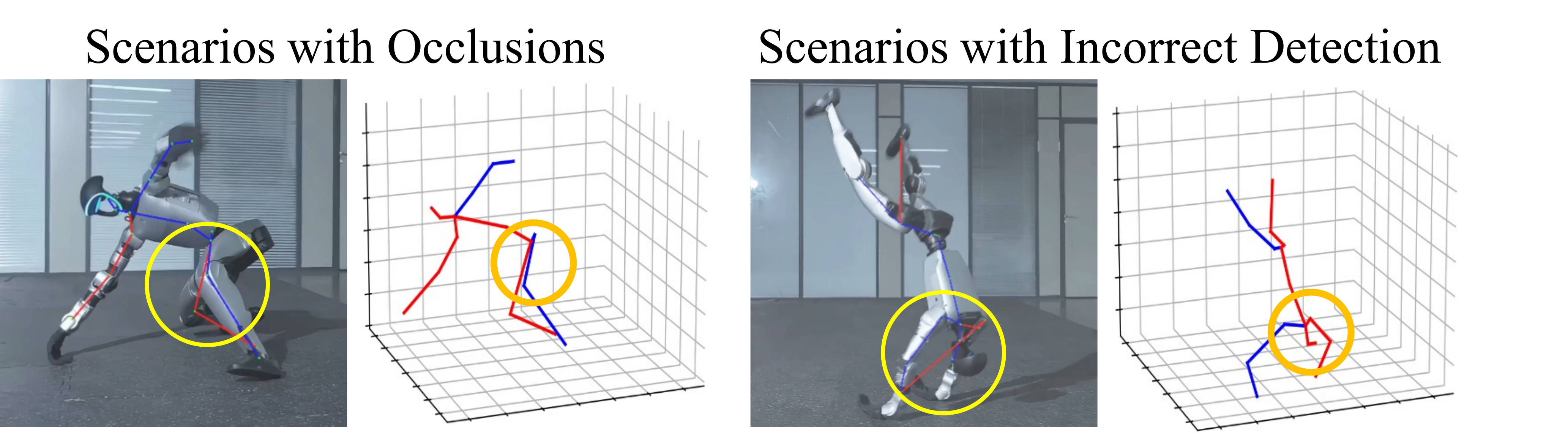} 
\caption{Zero-shot qualitative results on humanoid robot.}
\label{fig:robot}
\end{figure}

\noindent\textbf{Zero-Shot Transfer to Humanoid Robot Pose Estimation.}
Figure~\ref{fig:robot} qualitatively demonstrates the zero-shot transfer of MASTR by directly applying the model pre-trained on Human3.6M to humanoid robot sequences without robot-specific fine-tuning. Despite the substantial domain gap, MASTR produces plausible 3D robot pose estimates under occlusions and imperfect 2D detections, indicating potential generalisation beyond human motion.

\section{Conclusion}
\label{conclusion}
In this work, we propose MASTR for video-based 3D human pose estimation. MASTR explicitly models spatial, temporal, and cross-joint cross-time correlations through three structurally specialised graph experts. It further introduces ASTER, a token-wise adaptive routing mechanism that adaptively balances these relations according to action-specific joint dynamics. Experiments demonstrate that MASTR achieves strong performance with high efficiency. Future work will explore extending MASTR to multi-person pose estimation and human-robot interaction.

\section{Acknowledgements}
{This work was supported by the European Union-funded projects RoboRoyale and SENSROBEES.}
\bibliography{aaai2027}

@String(CVPR  = {IEEE Conf. Comput. Vis. Pattern Recog.})

@String(ICCV  = {Int. Conf. Comput. Vis.})

@String(ECCV  = {Eur. Conf. Comput. Vis.})

@String(NeurIPS = {Adv. Neural Inform. Process. Syst.})

@String(ICML  = {Int. Conf. Mach. Learn.})

@String(ICLR  = {Int. Conf. Learn. Represent.})

@String(AAAI  = {AAAI})

@String(IJCAI = {IJCAI})

@String(ICPR  = {Int. Conf. Pattern Recog.})

@String(JMLR  = {J. Mach. Learn. Res.})

@String(TVCG  = {IEEE Trans. Vis. Comput. Graph.})

@String(TCSVT = {IEEE Trans. Circuit Syst. Video Technol.})

@String(CVPR  = {CVPR})

@String(ICCV  = {ICCV})

@String(ECCV  = {ECCV})

@String(NeurIPS = {NeurIPS})

@String(ICML  = {ICML})

@String(ICLR  = {ICLR})

@String(ICPR  = {ICPR})

@String(JMLR  = {JMLR})

@String(TVCG  = {IEEE TVCG})

@String(TCSVT = {IEEE TCSVT})

@article{adeli2020sociallyrobot,
  title={Socially and contextually aware human motion and pose forecasting},
  author={Adeli, Vida and Adeli, Ehsan and Reid, Ian and Niebles, Juan Carlos and Rezatofighi, Hamid},
  journal={IEEE RAL},
  volume={5},
  number={4},
  pages={6033--6040},
  year={2020},
}

@article{mu2025comprehensiveMOEreview,
  title={A comprehensive survey of mixture-of-experts: Algorithms, theory, and applications},
  author={Mu, Siyuan and Lin, Sen},
  journal={arXiv},
  year={2025}
}

@InProceedings{MOE_survey,
      title={Twenty Years of Mixture of Experts}, 
      author={Seniha Esen Yuksel and Joseph N. Wilson and Paul D. Gader},
      year={2012},
      booktitle = {TNNLS}
}

@article{riquelme2021scaling,
  title={Scaling vision with sparse mixture of experts},
  author={Riquelme, Carlos and Puigcerver, Joan and Mustafa, Basil and Neumann, Maxim and Jenatton, Rodolphe and Susano Pinto, Andr{\'e} and Keysers, Daniel and Houlsby, Neil},
  journal={NeurIPS},
  volume={34},
  pages={8583--8595},
  year={2021}
}

@inproceedings{wang2020deepmixoe,
  title={Deep mixture of experts via shallow embedding},
  author={Wang, Xin and Yu, Fisher and Dunlap, Lisa and Ma, Yi-An and Wang, Ruth and Mirhoseini, Azalia and Darrell, Trevor and Gonzalez, Joseph E},
  booktitle={UAI},
  pages={552--562},
  year={2020},
}

@inproceedings{abu2020nMOE,
  title={N-gcn: Multi-scale graph convolution for semi-supervised node classification},
  author={Abu-El-Haija, Sami and Kapoor, Amol and Perozzi, Bryan and Lee, Joonseok},
  booktitle={UAI},
  pages={841--851},
  year={2020},
}

@article{hu2021graphMOEClass,
  title={Graph classification by mixture of diverse experts},
  author={Hu, Fenyu and Wang, Liping and Wu, Shu and Wang, Liang and Tan, Tieniu},
  journal={IJCAI},
  year={2022}
}

@inproceedings{kim2023learningmoe,
  title={Learning topology-specific experts for molecular property prediction},
  author={Kim, Suyeon and Lee, Dongha and Kang, SeongKu and Lee, Seonghyeon and Yu, Hwanjo},
  booktitle={AAAI},
  volume={37},
  pages={8291--8299},
  year={2023}
}

@article{wang2023graphMOE,
  title={Graph mixture of experts: Learning on large-scale graphs with explicit diversity modeling},
  author={Wang, Haotao and Jiang, Ziyu and You, Yuning and Han, Yan and Liu, Gaowen and Srinivasa, Jayanth and Kompella, Ramana and Wang, Zhangyang and others},
  journal={Neurips},
  volume={36},
  pages={50825--50837},
  year={2023}
}

@inproceedings{puigcerver2023softmoe,
  title={From sparse to soft mixtures of experts},
  author={Puigcerver, Joan and Riquelme, Carlos and Mustafa, Basil and Houlsby, Neil},
  booktitle={ICLR},
  year={2014},
}

@article{muqeeth2023softrouting,
  title={Soft merging of experts with adaptive routing},
  author={Muqeeth, Mohammed and Liu, Haokun and Raffel, Colin},
  journal={arXiv},
  year={2023}
}

@inproceedings{zhong2024lory,
  title={Lory: Fully differentiable mixture-of-experts for autoregressive language model pre-training},
  author={Zhong, Zexuan and Xia, Mengzhou and Chen, Danqi and Lewis, Mike},
  booktitle={COLM},
  year={2024},
}

@inproceedings{
kipf2016GCN,
title={Semi-Supervised Classification with Graph Convolutional Networks},
author={Thomas N. Kipf and Max Welling},
booktitle={ICLR},
year={2017},
}

@article{rossol2015multisensor,
  title={A multisensor technique for gesture recognition through intelligent skeletal pose analysis},
  author={Rossol, Nathaniel and Cheng, Irene and Basu, Anup},
  journal={Trans. Hum.-Mach. Syst.},
  volume={46},
  number={3},
  pages={350--359},
  year={2015},
}

@inproceedings{shotton2011real,
  title={Real-time human pose recognition in parts from single depth images},
  author={Shotton, Jamie and Fitzgibbon, Andrew and Cook, Mat and Sharp, Toby and Finocchio, Mark and Moore, Richard and Kipman, Alex and Blake, Andrew},
  booktitle={CVPR},
  pages={1297--1304},
  year={2011},
}

@inproceedings{anvari20223d,
  title={3d human body pose estimation in virtual reality: A survey},
  author={Anvari, Taravat and Park, Kyoungju},
  booktitle={ICTC},
  pages={624--628},
  year={2022},
}

@article{hagbi2010shape,
  title={Shape recognition and pose estimation for mobile augmented reality},
  author={Hagbi, Nate and Bergig, Oriel and El-Sana, Jihad and Billinghurst, Mark},
  journal={TVCG},
  volume={17},
  number={10},
  pages={1369--1379},
  year={2010},
}

@inproceedings{marisca2025oversquashing,
title={Over-squashing in Spatiotemporal Graph Neural Networks},
author={Marisca, Ivan and Bamberger, Jacob and Alippi, Cesare and Bronstein, Michael M},
booktitle={NeurIPS},
year={2025}
}

@inproceedings{zhang2022mixste,
  author       = {Jinlu Zhang and
                  Zhigang Tu and
                  Jianyu Yang and
                  Yujin Chen and
                  Junsong Yuan},
  title        = {MixSTE: Seq2seq Mixed Spatio-Temporal Encoder for 3D Human Pose Estimation
                  in Video},
  booktitle    = {CVPR},
  pages        = {13222--13232},
  year         = {2022},
}

@inproceedings{tang2023stcformer,
  title={3d human pose estimation with spatio-temporal criss-cross attention},
  author={Tang, Zhenhua and Qiu, Zhaofan and Hao, Yanbin and Hong, Richang and Yao, Ting},
  booktitle={CVPR},
  pages={4790--4799},
  year={2023}
}

@inproceedings{peng2024ktpformer,
  title={Ktpformer: Kinematics and trajectory prior knowledge-enhanced transformer for 3d human pose estimation},
  author={Peng, Jihua and Zhou, Yanghong and Mok, PY},
  booktitle={CVPR},
  pages={1123--1132},
  year={2024}
}

@inproceedings{huang2025posemamba,
  title={Posemamba: Monocular 3d human pose estimation with bidirectional global-local spatio-temporal state space model},
  author={Huang, Yunlong and Liu, Junshuo and Xian, Ke and Qiu, Robert Caiming},
  booktitle={AAAI},
  volume={39},
  number={4},
  pages={3842--3850},
  year={2025}
}

@inproceedings{li2022mhformer,
  title={Mhformer: Multi-hypothesis transformer for 3d human pose estimation},
  author={Li, Wenhao and Liu, Hong and Tang, Hao and Wang, Pichao and Van Gool, Luc},
  booktitle={CVPR},
  pages={13147--13156},
  year={2022}
}

@article{fedus2022switch,
  title={Switch transformers: Scaling to trillion parameter models with simple and efficient sparsity},
  author={Fedus, William and Zoph, Barret and Shazeer, Noam},
  journal={JMLR},
  volume={23},
  number={120},
  pages={1--39},
  year={2022}
}

@article{vaswani2017attention,
  title={Attention is all you need},
  author={Vaswani, Ashish and Shazeer, Noam and Parmar, Niki and Uszkoreit, Jakob and Jones, Llion and Gomez, Aidan N and Kaiser, {\L}ukasz and Polosukhin, Illia},
  journal={NeurIPS},
  volume={30},
  year={2017}
}

@inproceedings{zheng2021poseformer,
  title={3d human pose estimation with spatial and temporal transformers},
  author={Zheng, Ce and Zhu, Sijie and Mendieta, Matias and Yang, Taojiannan and Chen, Chen and Ding, Zhengming},
  booktitle={ICCV},
  pages={11656--11665},
  year={2021}
}

@inproceedings{zhao2023poseformerv2,
  title={Poseformerv2: Exploring frequency domain for efficient and robust 3d human pose estimation},
  author={Zhao, Qitao and Zheng, Ce and Liu, Mengyuan and Wang, Pichao and Chen, Chen},
  booktitle={CVPR},
  pages={8877--8886},
  year={2023}
}

@inproceedings{mehraban2024motionagformer,
  title={Motionagformer: Enhancing 3d human pose estimation with a transformer-gcnformer network},
  author={Mehraban, Soroush and Adeli, Vida and Taati, Babak},
  booktitle={WACV},
  pages={6920--6930},
  year={2024}
}

@inproceedings{zhao2022graformer,
  title={Graformer: Graph-oriented transformer for 3d pose estimation},
  author={Zhao, Weixi and Wang, Weiqiang and Tian, Yunjie},
  booktitle={CVPR},
  pages={20438--20447},
  year={2022}
}

@inproceedings{zhu2023motionbert,
  title={Motionbert: A unified perspective on learning human motion representations},
  author={Zhu, Wentao and Ma, Xiaoxuan and Liu, Zhaoyang and Liu, Libin and Wu, Wayne and Wang, Yizhou},
  booktitle={ICCV},
  pages={15085--15099},
  year={2023}
}

@inproceedings{black2023understandinger,
  title={Understanding oversquashing in gnns through the lens of effective resistance},
  author={Black, Mitchell and Wan, Zhengchao and Nayyeri, Amir and Wang, Yusu},
  booktitle={ICML},
  pages={2528--2547},
  year={2023},
}

@inproceedings{
hu2025timefilter,
title={TimeFilter: Patch-Specific Spatial-Temporal Graph Filtration for Time Series Forecasting},
author={Yifan Hu and Guibin Zhang and Peiyuan Liu and Disen Lan and Naiqi Li and Dawei Cheng and Tao Dai and Shu-Tao Xia and Shirui Pan},
booktitle={ICML},
year={2025},
}

@article{li2025h2ot,
  title={H$_2$OT: Hierarchical Hourglass Tokenizer for Efficient Video Pose Transformers},
  author={Li, Wenhao and Liu, Mengyuan and Liu, Hong and Wang, Pichao and Lu, Shijian and Sebe, Nicu},
  journal={TPAMI},
  year={2025}
}

@article{li2025unified,
  title={Unified Spatial-Temporal Edge-Enhanced Graph Networks for Pedestrian Trajectory Prediction},
  author={Li, Ruochen and Qiao, Tanqiu and Katsigiannis, Stamos and Zhu, Zhanxing and Shum, Hubert PH},
  journal={TCSVT},
  year={2025},
  publisher={IEEE}
}

@inproceedings{liu2025tcpformer,
  title={Tcpformer: Learning temporal correlation with implicit pose proxy for 3d human pose estimation},
  author={Liu, Jiajie and Liu, Mengyuan and Liu, Hong and Li, Wenhao},
  booktitle={AAAI},
  volume={39},
  number={5},
  pages={5478--5486},
  year={2025}
}

@inproceedings{devlin2019bert,
  title={Bert: Pre-training of deep bidirectional transformers for language understanding},
  author={Devlin, Jacob and Chang, Ming-Wei and Lee, Kenton and Toutanova, Kristina},
  booktitle={NAACL-HLT},
  pages={4171--4186},
  year={2019}
}

@inproceedings{dosovitskiy2020imagedetr,
  title={An image is worth 16x16 words: Transformers for image recognition at scale},
  author={Dosovitskiy, Alexey and Beyer, Lucas and Kolesnikov, Alexander and Weissenborn, Dirk and Zhai, Xiaohua and Unterthiner, Thomas and Dehghani, Mostafa and Minderer, Matthias and Heigold, Georg and Gelly, Sylvain and others},
   booktitle={ICLR},
  year={2021}
}

@article{huang2021commonken,
  title={Common kinematic synergies of various human locomotor behaviours},
  author={Huang, Bo and Xiong, Caihua and Chen, Wenbin and Liang, Jiejunyi and Sun, Bai-Yang and Gong, Xuan},
  journal={Royal Society open science},
  volume={8},
  number={4},
  year={2021},
}

@article{dounskaia2010control,
  title={Control of human limb movements: the leading joint hypothesis and its practical applications},
  author={Dounskaia, Natalia},
  journal={ESSR},
  volume={38},
  number={4},
  pages={201--208},
  year={2010},
}

@article{eschenhagen2023kronecker,
  title={Kronecker-factored approximate curvature for modern neural network architectures},
  author={Eschenhagen, Runa and Immer, Alexander and Turner, Richard and Schneider, Frank and Hennig, Philipp},
  journal={Neurips},
  volume={36},
  pages={33624--33655},
  year={2023}
}

@article{h36m,
  title={Human3.6{M}: Large scale datasets and predictive methods for {3D} human sensing in natural environments},
  author={Ionescu, Catalin and Papava, Dragos and Olaru, Vlad and Sminchisescu, Cristian},
  journal={TPAMI},
  volume={36},
  number={7},
  pages={1325--1339},
  year={2013},
}

@inproceedings{3dhp,
  title={Monocular {3D} human pose estimation in the wild using improved {CNN} supervision},
  author={Mehta, Dushyant and Rhodin, Helge and Casas, Dan and Fua, Pascal and Sotnychenko, Oleksandr and Xu, Weipeng and Theobalt, Christian},
  booktitle={3DV},
  pages={506--516},
  year={2017},
}

@article{xie2025hogformer,
  title={Hogformer: high-order graph convolution transformer for 3d human pose estimation},
  author={Xie, Yuhong and Hong, Chaoqun and Zhuang, Weiwei and Liu, Lijuan and Li, Jie},
  journal={IJMLC},
  volume={16},
  number={1},
  pages={599--610},
  year={2025},
}

@inproceedings{chen2023hdformer,
  title={Hdformer: High-order directed transformer for 3d human pose estimation},
  author={Chen, Hanyuan and He, Jun-Yan and Xiang, Wangmeng and Cheng, Zhi-Qi and Liu, Wei and Liu, Hanbing and Luo, Bin and Geng, Yifeng and Xie, Xuansong},
  booktitle={IJCAI},
  year={2023}
}

@article{jin2025moesparsity,
  title={Sparsity-Controllable Dynamic Top-p MoE for Large Foundation Model Pre-training},
  author={Jin, Can and Peng, Hongwu and Xiang, Mingcan and Zhang, Qixin and Yuan, Xiangchi and Hasan, Amit and Dibua, Ohiremen and Gong, Yifan and Kang, Yan and Metaxas, Dimitris N},
  journal={arXiv},
  year={2025}
}

@inproceedings{shan2022pstmo,
  title={P-stmo: Pre-trained spatial temporal many-to-one model for 3d human pose estimation},
  author={Shan, Wenkang and Liu, Zhenhua and Zhang, Xinfeng and Wang, Shanshe and Ma, Siwei and Gao, Wen},
  booktitle={ECCV},
  pages={461--478},
  year={2022},
}

@inproceedings{yu2023glagcn,
  title={Gla-gcn: Global-local adaptive graph convolutional network for 3d human pose estimation from monocular video},
  author={Yu, Bruce XB and Zhang, Zhi and Liu, Yongxu and Zhong, Sheng-hua and Liu, Yan and Chen, Chang Wen},
  booktitle={ICCV},
  pages={8818--8829},
  year={2023}
}

@inproceedings{lee2024testam,
 title = {{TESTAM}: A Time-Enhanced Spatio-Temporal Attention Model with Mixture of Experts},
 author = {Hyunwook Lee and Sungahn Ko},
 booktitle = {ICLR},
 year = {2024},
}

@article{li2025VITE,
  title={ViTE: Virtual Graph Trajectory Expert Router for Pedestrian Trajectory Prediction},
  author={Li, Ruochen and Zhu, Zhanxing and Qiao, Tanqiu and Shum, Hubert PH},
  journal={arXiv},
  year={2025}
}

@article{lepikhin2020gshard,
  title={Gshard: Scaling giant models with conditional computation and automatic sharding},
  author={Lepikhin, Dmitry and Lee, HyoukJoong and Xu, Yuanzhong and Chen, Dehao and Firat, Orhan and Huang, Yanping and Krikun, Maxim and Shazeer, Noam and Chen, Zhifeng},
  journal={arXiv},
  year={2020}
}

@inproceedings{du2022glam,
  title={Glam: Efficient scaling of language models with mixture-of-experts},
  author={Du, Nan and Huang, Yanping and Dai, Andrew M and Tong, Simon and Lepikhin, Dmitry and Xu, Yuanzhong and Krikun, Maxim and Zhou, Yanqi and Yu, Adams Wei and Firat, Orhan and others},
  booktitle={ICML},
  pages={5547--5569},
  year={2022},
}

@inproceedings{qiao2024category,
  title={From category to scenery: An end-to-end framework for multi-person human-object interaction recognition in videos},
  author={Qiao, Tanqiu and Li, Ruochen and Li, Frederick WB and Shum, Hubert PH},
  booktitle={ICPR},
  pages={262--277},
  year={2024},
}

@article{qiao2025geometricGNN,
  title={Geometric visual fusion graph neural networks for multi-person human-object interaction recognition in videos},
  author={Qiao, Tanqiu and Li, Ruochen and Li, Frederick WB and Kubotani, Yoshiki and Morishima, Shigeo and Shum, Hubert PH},
  journal={ESWA},
  year={2025},
}

@inproceedings{wu2026LK3DHPE,
  title={Learning knowledge from textual descriptions for 3D human pose estimation},
  author={Wu, Yi and Li, Jingtian and Wang, Shangfei and Li, Guoming and Mao, Meng and Tan, Linxiang},
  booktitle={AAAI},
  volume={40},
  number={13},
  pages={10835--10843},
  year={2026}
}

@article{li2025bpsgcn,
  title={Bp-sgcn: Behavioral pseudo-label informed sparse graph convolution network for pedestrian and heterogeneous trajectory prediction},
  author={Li, Ruochen and Katsigiannis, Stamos and Kim, Tae-Kyun and Shum, Hubert PH},
  journal={TNNLS},
  year={2025},
}

@article{li2026MASC,
  title={Motion-Adaptive Multi-Scale Temporal Modelling with Skeleton-Constrained Spatial Graphs for Efficient 3D Human Pose Estimation},
  author={Li, Ruochen and Chen, Shuang and Arvin, Farshad and Atapour-Abarghouei, Amir and others},
  journal={IJCNN},
  year={2026}
}

@article{li2026hstgformer,
  title={HSTGFormer: Hyper Spatial-Temporal Graph Transformer for 3D Human Pose Estimation},
  author={Li, Ruochen and Chen, Shuang and Arvin, Farshad and Atapour-Abarghouei, Amir and others},
  journal={arXiv},
  year={2026}
}

\end{document}